\pdfoutput=1

\documentclass[sigconf]{acmart}

\AtBeginDocument{%
  }

\setcopyright{acmlicensed}
\acmConference[AdKDD '26]{Proceedings of the AdKDD 2026 Workshop at the 32nd ACM SIGKDD Conference on Knowledge Discovery and Data Mining}{August 9--13, 2026}{Jeju, South Korea}
\acmYear{2026}
\copyrightyear{2026}
\acmBooktitle{Proceedings of the 32nd ACM SIGKDD Conference on Knowledge Discovery and Data Mining (KDD '26), August 9--13, 2026, Jeju, South Korea}
\acmDOI{10.1145/XXXXXX.XXXXXX} 
\acmISBN{978-1-4503-XXXX-X/26/08} 

\usepackage{enumitem} 
\usepackage{multirow}
\usepackage{algorithm} 
\usepackage{algorithmic}
\usepackage{tikz} 
\usetikzlibrary{shapes, arrows, positioning, fit, backgrounds, shadows, calc}

\begin{document}

\title{RoLGaL: Robust Learning for CVR Prediction via Guardrail-Guided Labeling}

\author{Xiaoli Gao, Qiuping Xu, Amir Roshankar, Rong Jin}
\email{{emmagao, xqiuping, aroshank, rongjinml}@meta.com}
\affiliation{%
  \institution{Meta}
  \city{Bellevue}
  \state{WA}
  \country{USA}
}

\renewcommand{\shortauthors}{Gao et al.}

\begin{abstract}
Modern ads ranking systems update models daily or hourly to track shifting user behavior. However, continual training exposes CVR prediction to heterogeneous and non-stationary label noise from accidental clicks, delayed attribution, and system artifacts. Such noisy updates can overwrite stable user preference patterns, leading to catastrophic forgetting.

We introduce \textbf{RoLGaL} (\textbf{Ro}bust \textbf{L}earning with \textbf{Ga}uardrail-guided \textbf{L}abeling), a framework for robust continual CVR training. RoLGaL combines label diffusion, guardrail-guided correction, and a multi-head auxiliary architecture to construct adjusted labels for robust auxiliary training. Rather than replacing the serving target, RoLGaL uses these adjusted labels only in an auxiliary task, improving representation robustness while preserving primary-head calibration and adding zero inference latency.

On the Criteo Attribution dataset, RoLGaL improves AUC by 0.25\% and reduces LogLoss by 0.55\%. Under simulated label corruption, it achieves 0.31\% and 0.34\% AUC lifts at 1\% and 5\% noise, respectively. In large-scale A/B testing at a leading advertising platform, RoLGaL achieves a statistically significant 0.23\% lift in a primary revenue-related business metric with zero inference overhead. It has since been deployed across 10+ production CVR models, demonstrating practical impact at scale.
\end{abstract}



\maketitle
\section{Introduction}
\label{sec:intro}

Post-click conversion (CVR) models are central to online advertising, estimating the likelihood of valuable user actions such as purchases or app installs. To adapt to shifting user behavior and market dynamics, production systems continually refresh these models on recent data, often daily or hourly.

However, continual training also exposes CVR models to heterogeneous and non-stationary label noise. Observed conversion labels may be affected by accidental clicks, delayed or cross-device attribution, sparse feedback, and system-level logging artifacts. Because this noise varies across time, users, devices, and attribution windows, models must learn from recent data without allowing corrupted supervision to dominate the update. When noisy labels enter the training stream, their gradients can overwrite stable historical patterns, leading to noise overfitting and catastrophic forgetting.

Existing approaches typically address noisy-label learning or continual learning separately. Noisy-label methods often assume stationary corruption or rely on clean validation signals, while continual-learning methods usually assume reliable incoming data. In large-scale ads ranking, both assumptions are restrictive: labels are delayed and non-stationary, clean validation signals are difficult to obtain, and preserving calibrated CVR estimates is critical for downstream auction bidding.

We propose RoLGaL (Robust Learning with Guardrail-Guided Labeling), a calibration-preserving framework for robust continual CVR training. RoLGaL combines three components: (1) \textbf{label diffusion}, a diffusion-inspired probabilistic correction step that produces denoised soft targets; (2) \textbf{temporal guardrails}, which compare recovered labels against stable reference signals to flag high-risk updates; and (3) a \textbf{multi-head auxiliary architecture}, which aggregates multiple denoising views to improve robustness under heterogeneous noise. RoLGaL is implemented as an auxiliary task in a multi-task learning setup: the primary head trains on observed labels to preserve calibration, while the auxiliary head learns from adjusted labels to regularize the shared representation. This design places robustness in the representation learning process while leaving the bid-critical serving target unchanged. At inference time, the auxiliary head is discarded, yielding zero latency overhead.

Our contributions are:
\begin{itemize}
\item We introduce RoLGaL, a calibration-preserving robust continual training framework that combines probabilistic label correction and guardrail-guided adjustment for noisy CVR supervision.
\item Offline experiments on Criteo show a 0.25\% AUC improvement and stronger robustness under simulated label corruption, with 0.31\% and 0.34\% AUC lifts at 1\% and 5\% noise.
\item A large-scale production A/B test shows a statistically significant 0.23\% lift in a primary revenue-related business metric with zero inference latency overhead, followed by deployment across 10+ production CVR models.
\end{itemize}

\section{Related Work}
\label{sec:related}
Existing methods in conversion prediction typically treat noisy-label learning, continual learning, and knowledge distillation in isolation. In learning from noisy labels, approaches like transition matrices \cite{patrini2017making} or loss-based sample selection \cite{han2018coteaching, li2020dividemix} often assume stationary noise patterns. Recent recommendation models \cite{chua2024unified, he2024double} improve implicit feedback modeling but do not directly address non-stationary supervision in continual ads training. This is limiting in ads systems, where noise can fluctuate by time, device, attribution window, and logging condition. RoLGaL addresses this dynamic environment through instance-level soft-label correction and temporal guardrails.

Continual learning methods use regularization \cite{kirkpatrick2017overcoming} or replay \cite{lopez2017gradient} to mitigate catastrophic forgetting. However, they usually assume reliable incoming data; replaying noisy samples may preserve corrupted patterns. Similarly, meta-learning approaches for sample reweighting \cite{ren2018learning, shu2019meta} often require clean validation sets, which are difficult to obtain in streaming ads systems. RoLGaL instead validates incoming supervision against temporal reference signals and applies corrected targets through an auxiliary task, keeping the primary task trained on observed labels for calibration.

RoLGaL is also related to knowledge distillation \cite{hinton2015distilling, zhu2020ensembled, gui2023calibration} and label smoothing \cite{szegedy2016rethinking}. Unlike standard distillation, which transfers teacher supervision broadly, RoLGaL uses dynamic checkpoint-based references as guardrails and applies correction selectively to high-risk samples. Unlike label smoothing, which applies a uniform penalty to all labels, RoLGaL produces instance-dependent adjusted labels. We compare against both methods experimentally. The main distinction of RoLGaL is its production-oriented integration: guardrail-guided label adjustment regularizes the shared representation while keeping the serving head and inference path unchanged.

\section{Problem Formulation}
\label{sec:problem}

In continual ads ranking, time is discretized into steps $t=1,\dots,T$. At each step, the system receives a batch $\mathcal{D}_t=\{(x_i,y_i)\}_{i=1}^{N_t}$, where $x_i$ denotes user-ad features and $y_i\in\{0,1\}$ is the observed conversion label. The model $f_\theta(x)\in[0,1]$ is initialized from the previous checkpoint and updated on the current batch using binary cross-entropy.

Observed labels may differ from latent user intent $\tilde{y}_i$ due to accidental clicks, delayed or cross-device attribution, logging artifacts, and other system-level effects. We model this as instance- and time-dependent noise:
\[
P(y_i \neq \tilde{y}_i \mid x_i)=\eta(x_i,t).
\]
Unlike standard noisy-label settings with stationary corruption, ads label noise changes over time and across segments. Continual training on such streams can cause both noise overfitting and catastrophic forgetting, where gradients from recent noisy batches overwrite stable historical preference patterns.

Our goal is to minimize the expected risk with respect to latent intent,
\[
\mathcal{J}(\theta)=\mathbb{E}_{(x,\tilde{y})}\left[\ell(f_\theta(x),\tilde{y})\right],
\]
while only observing corrupted labels. In production CVR systems, however, directly replacing observed labels may shift the predicted probability distribution and harm calibration. RoLGaL therefore approximates this objective by constructing denoised surrogate labels for auxiliary regularization, while keeping the primary prediction task trained on observed labels.

\section{RoLGaL Framework}
\label{sec:RoLGaL}
To address noisy continual training and catastrophic forgetting, we introduce \textbf{RoLGaL}. RoLGaL constructs adjusted labels for robust auxiliary training rather than directly replacing the primary training target. The framework refines raw observed labels through three sequential stages.
\begin{enumerate}
\item \textbf{Label Diffusion:} A diffusion-inspired probabilistic correction step that produces denoised soft labels.
\item \textbf{Guardrail-guided Judgment:} Validating the recovered labels against stable reference signals.
\item \textbf{Adaptive Label Adjustment:} Combining the recovered signal and guardrail judgment into a final adjusted label $y^a$ for the auxiliary task.
\end{enumerate}
To improve robustness against heterogeneous noise, we extend this pipeline into a \textbf{Multi-Head architecture}. Instead of relying on a single set of correction parameters, multiple parallel heads run the above stages with different noise and guardrail sensitivities. This provides multiple denoising views while keeping the serving path unchanged.

\begin{figure}[tbh]
\centering
\includegraphics[width=1.0\linewidth]{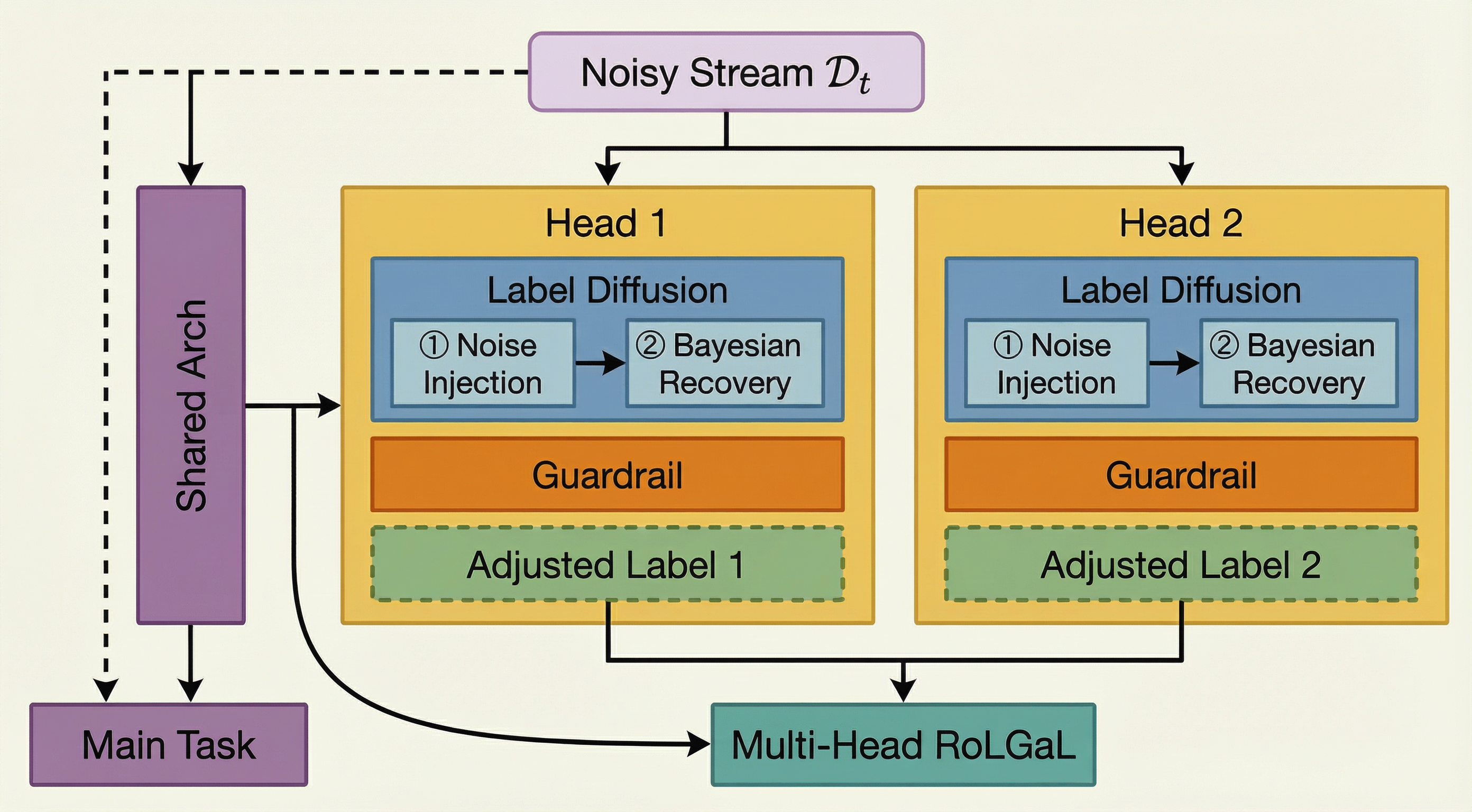}
\caption{\textbf{RoLGaL Framework.} The framework operates within a shared-bottom multi-task learning architecture. The noisy stream is processed by parallel RoLGaL heads, shown here with two heads for illustration. Each head applies label diffusion and guardrail-guided judgment to produce adjusted labels. The main task is supervised by raw observed labels $y^{obs}$ to preserve calibration, while the RoLGaL auxiliary task is supervised by adjusted labels $y^a$ to improve representation robustness. At serving time, the auxiliary head is discarded, yielding zero inference overhead.}
\label{fig:RoLGaL_compact}
\end{figure}

Finally, we integrate these components using a \textbf{Joint Training Strategy}. The adjusted labels supervise an auxiliary task, while the primary ranking task continues to use raw observed labels. This design allows RoLGaL to improve representation robustness without directly shifting the primary prediction target, helping preserve calibration for production CVR serving. Figure~\ref{fig:RoLGaL_compact} illustrates the overall framework.

\subsection{Label Diffusion}
\label{subsec:label-diffusion}
The Label Diffusion module produces soft corrected labels from noisy observations. Inspired by diffusion-style denoising, it uses a lightweight one-step probabilistic relaxation: an observation model that accounts for label noise, followed by Bayesian recovery of a soft target. Unlike full generative diffusion models, our goal is not to learn an iterative reverse process, but to obtain an efficient denoised label estimate suitable for continual ranking training.

{\bf Step 1: Noise Injection (Observation Model).} For each latent conversion intent $\tilde{y}_i \in \{0,1\}$, we view the observed label $y_i^{obs}$ as a noisy relaxed observation generated around the latent label:
\begin{equation}
\label{eq}
y_i^{obs} \mid \tilde{y}_i \sim N(\tilde{y}_i, \sigma^2),
\end{equation}
where $\sigma^2$ controls the assumed label-noise level.

{\bf Step 2: Bayesian Recovery.}
Given the noisy observation, we compute the posterior probability that the latent label is positive:
\begin{equation}
\label{eq-recovered-label}
y_i^* = P(\tilde{y}_i=1 \mid y_i^{obs})
= \frac{1}{1 + \left(\frac{1-p_i}{p_i}\right) \exp\left( \frac{1 - 2y_i^{obs}}{2\sigma^2} \right)},
\end{equation}
where $p_i$ denotes the prior conversion probability, approximating $E[\tilde{y}_i \mid x_i]$ for input feature $x_i$. The resulting $y_i^*$ is a soft corrected label that smooths unreliable binary supervision before guardrail-based validation.

\subsection{Guardrail-guided Judgment}
While Label Diffusion provides a soft corrected label, it cannot by itself determine whether the correction is consistent with historically learned user-ad patterns. To address this, we introduce a \textbf{guardrail label} $y_i^g$, a temporal reference signal used to detect high-risk deviations. This signal can be derived from the \textbf{production model} or previous checkpoint predictions, a \textbf{teacher model} that provides soft supervision, or \textbf{heuristic rules} that encode domain constraints such as dwell-time thresholds.

In our framework, $y_i^g$ acts as a conservative reference rather than a clean-label oracle. Unlike model ensembles that mainly reduce variance, or self-training methods that may amplify memorized noise, the guardrail compares the recovered label against a slower-moving reference signal. This helps identify samples whose corrected labels strongly contradict established patterns, while still allowing moderate changes that may reflect genuine distribution shift.

Specifically, we evaluate the quality of the recovered label $y_i^*$ by computing its distance from the guardrail. If this distance exceeds a stability threshold $\tau$, the sample contradicts established patterns and is flagged as \textbf{Risky} ($r_i=1$); otherwise, it is deemed \textbf{Safe} ($r_i=0$):
\begin{equation}
\label{eq-guardrail-ind}
    r_i = I\left ({\rm Dist}(y_i^*, y_i^g)>\tau\right ).
\end{equation}
This distance metric can be an absolute difference or a log odds ratio. In our experiments, we use the log odds ratio and set $\tau \in [1, 2]$. This selective judgment reduces the impact of abrupt noise-driven updates while allowing the model to adapt when the recovered signal remains consistent with the temporal reference.

\subsection{Adaptive Label Adjustment}
\label{subsec:adjustment}
The final stage combines the recovered label $y_i^*$ and the guardrail-guided risk indicator $r_i$ into an \textbf{adjusted label} $y_i^a$. This label is used as the supervision target for the RoLGaL auxiliary task.

We use an adaptive mixing strategy:
\begin{equation}
y_i^a = (1-r_i) \cdot y_i^* + r_i \cdot \left( c_i y_i^g + (1-c_i) y_i^* \right),
\end{equation}
where $c_i \in [0,1]$ controls how strongly the guardrail label is trusted for risky samples. Safe samples ($r_i=0$) use the recovered label $y_i^*$, while risky samples ($r_i=1$) interpolate between the recovered label and the guardrail label.

In our standard setup, we set $c_i=1$ for confirmed high-risk samples, simplifying the logic to a direct gating mechanism:
\begin{equation}
    y_i^a = 
    \begin{cases} 
      y_i^* & \text{if } r_i = 0 \text{ (Safe)} \\
      y_i^g & \text{if } r_i = 1 \text{ (Risky)}
    \end{cases}
\end{equation}
The adjusted label is applied only to the auxiliary task, allowing RoLGaL to regularize the shared representation without directly changing the primary calibrated training target.

\subsection{Multi-Head Architecture}
\label{subsec:multihead}

A single noise variance $\sigma^2$ or guardrail threshold $\tau$ may not fit all samples in a non-stationary ads stream. To reduce sensitivity to any single correction setting, RoLGaL uses a lightweight multi-head auxiliary design. Each head $k \in \{1,\dots,K\}$ runs the same correction pipeline with a distinct configuration:
\begin{equation}
\label{eq: Phi_k}
\Phi_k = \{ \sigma_k^2, \tau_k \}.
\end{equation}
This produces head-specific adjusted labels $y_{i,k}^a$, each corresponding to a different noise and guardrail sensitivity.

The auxiliary loss aggregates the supervision from all heads:
\begin{equation}
\label{eq}
\mathcal{L}_{aux}(\mathcal{B}) = \sum_{k=1}^K \omega_k \cdot \ell_{BCE}(\hat{p}^a; \mathcal{B}_k),
\end{equation}
where $\omega_k$ is the head weight, typically uniform with $\omega_k=1/K$. For each head,
\begin{equation}
\label{eq}
\ell_{BCE}(\hat{p}^a; \mathcal{B}_k) = -\sum_{i \in \mathcal{B}} \left[ y^a_{i,k}\log \hat{p}^a_i + (1- y^a_{i,k})\log (1-\hat{p}^a_i) \right].
\end{equation}

This averaged auxiliary objective prevents the representation from depending on a single correction view. In practice, we keep $K$ small to avoid unnecessary complexity; unless otherwise specified, we use $K=2$.

\subsection{Implementation: Joint Training Strategy}
\label{subsec:mtl}

Directly replacing observed labels with adjusted labels may shift the predicted distribution, which is undesirable in ads systems where auction bidding depends on calibrated CVR estimates. To balance robustness and calibration, RoLGaL is implemented as an auxiliary task in a Shared-Bottom multi-task learning (MTL) architecture.

\textbf{Architecture \& Joint Loss.} A shared encoder $f_\theta$ maps input $x_i$ to a latent representation $h_i$. This feeds into two branches: a \textbf{Primary Head} predicting $\hat{p}^m = {\rm Sigmoid}(h_i^T w_{main})$ trained on raw labels $y_i^{obs}$ to preserve the serving target distribution, and a \textbf{RoLGaL Auxiliary Head} predicting $\hat{p}^a = {\rm Sigmoid}(h_i^T w_{aux})$ trained on adjusted labels $y_i^a$ to regularize the shared representation. The model is trained end-to-end via:

\begin{equation}
\label{eq:L_total}
    \mathcal{L}_{total} = \ell_{BCE}(\hat{p}^m; \mathcal{B}) + \lambda \mathcal{L}_{aux}(\mathcal{B})
\end{equation}

where $\lambda$ controls the strength of the auxiliary robustness objective. By jointly optimizing these objectives, RoLGaL improves the shared representation using corrected supervision while keeping the production-serving head trained on empirical labels.

\textbf{Inference.} At serving time, the auxiliary head is discarded, yielding zero inference latency overhead.

\section{Experiments}
\label{sec:experiments}

We evaluate RoLGaL in two complementary settings. First, we conduct public benchmark experiments on the Criteo Attribution Dataset to evaluate offline ranking quality, robustness to injected label noise, and component-level contributions. Second, we validate RoLGaL in a large-scale production ads system through online A/B testing and subsequent deployment across multiple conversion ranking models.

This design separates controlled methodological validation from deployment validation. The public benchmark experiments use reproducible noisy-label stress tests to compare methods as supervision quality degrades. These synthetic corruptions do not capture every form of production attribution noise, but they provide a controlled setting for measuring robustness. The production evaluation then tests whether the same auxiliary-task design translates into practical gains under real ads-system constraints, including calibration requirements, serving latency, and online business impact. For public experiments, we report AUC and LogLoss. For production validation, we report online lift on a primary revenue-related business metric, together with deployment efficiency and rollout evidence.

\subsection{Public Benchmark Setup}

\textbf{Criteo Attribution Dataset.}
We conduct our primary controlled experiments on the Criteo Attribution Dataset~\citep{DiemertMeynet2017}, a widely adopted benchmark for industrial conversion prediction. The dataset contains over 16.5M chronologically ordered interactions with sparse conversion labels, making it suitable for streaming CVR prediction under label noise.

\textbf{Baseline Model.}
We use DCN-v2~\citep{wang2021dcnv2}, a strong backbone for conversion prediction, as the base architecture for all methods. This ensures that observed gains come from RoLGaL's robust-training strategy rather than backbone differences.

\textbf{Streaming Setup and Guardrail Generation.}
We simulate continual learning using a chronological split. The first 14 of 31 days are used as a warm-up period to train an initial stable model. The next 7 days are used to train the baseline and RoLGaL models from the warm-up checkpoint. For the remaining 10 days, we use streaming evaluation: the model is updated on daily batch $\mathcal{D}_t$ and evaluated on the subsequent day $\mathcal{D}_{t+1}$.

To generate guardrail labels without data leakage, we use historical self-supervision. For each incoming batch $\mathcal{D}_t$, the frozen checkpoint from the previous step, $f_{\theta_{t-1}}$, performs forward inference before any update on the current batch. These predictions serve as guardrail labels $\{y_t^g\}$, anchoring the judgment to the model's previously learned distribution.

\textbf{Noise Injection Simulation.}
To evaluate robustness under controlled corruption, we flip each training label with probability $\eta_{noise}$:

\[
P(y^{obs} \neq \tilde{y}) = \eta_{noise}.
\]

We evaluate $\eta_{noise} \in \{0.01, 0.05, 0.10\}$ to test model stability from mild to aggressive label corruption.

\subsection{Public Benchmark Results}

We compare RoLGaL with the baseline model and two common robust-training baselines: Label Smoothing (LS) and Knowledge Distillation (KD). Each configuration is evaluated across three independent trials; we report mean performance, standard deviation, and relative lift. Unless otherwise specified, Multihead RoLGaL uses $K=2$ heads.

\begin{table}[h]
\centering
\small
\vspace{-2mm}
\caption{Main Results on Criteo. We report Mean $\pm$ Std and relative lift from the baseline across 3 trials.}
\vspace{-2mm}
\setlength{\tabcolsep}{2.5pt}
\begin{tabular}{lcc}
\toprule
\textbf{Method} & \textbf{AUC} ($\uparrow$) & \textbf{LogLoss} ($\downarrow$) \\
\midrule
Baseline & $0.9027 \pm 0.0002$ & $0.12563 \pm 0.00013$ \\
Label Smoothing & $0.9027 \pm 0.0003$ \footnotesize{(+0.00\%)} & $0.12556 \pm 0.00008$ \footnotesize{(-0.08\%)} \\
Knowledge Distillation & $0.9047 \pm 0.0003$ \footnotesize{(+0.22\%)} & $\mathbf{0.12488 \pm 0.00025}$ \footnotesize{(\textbf{-0.60\%})} \\
Singlehead RoLGaL & $0.9048 \pm 0.0003$ \footnotesize{(+0.23\%)} & $0.12506 \pm 0.00017$ \footnotesize{(-0.46\%)} \\
\textbf{Multihead RoLGaL} & $\mathbf{0.9050 \pm 0.0003}$ \footnotesize{(\textbf{+0.25\%})} & $0.12494 \pm 0.00021$ \footnotesize{(-0.55\%)} \\
\bottomrule
\end{tabular}
\label{tab:main_results}
\vspace{-2mm}
\end{table}

\paragraph{\textbf{Main Performance.}}
Table~\ref{tab:main_results} shows that LS provides limited benefit on clean Criteo data, while KD is a strong baseline, approaching RoLGaL in AUC and achieving the best point-wise LogLoss. Multihead RoLGaL obtains the best AUC lift (+0.25\%), and Singlehead RoLGaL is comparable to KD (+0.23\% vs. +0.22\%). These results show that RoLGaL is competitive with strong teacher-based supervision under clean benchmark conditions. We next evaluate robustness under injected label noise, where selective guardrail-guided correction becomes more important.

\subsection{Robustness to Label Noise}

To evaluate robustness under controlled label corruption, we inject random label noise into the Criteo training stream. For each training sample, we flip the observed label with probability $\eta$, while keeping the evaluation labels unchanged. This setup is a controlled stress test rather than a complete model of production attribution noise.

\begin{table}[h]
\centering
\small
\vspace{-2mm}
\caption{\textbf{Robustness under Injected Noise ($\eta=0.01$).} RoLGaL outperforms LS and KD under noisy supervision.}
\vspace{-2mm}
\setlength{\tabcolsep}{3pt}
\begin{tabular}{lcc}
\toprule
\textbf{Method} & \textbf{AUC} ($\uparrow$) & \textbf{Lift} \\
\midrule
Baseline & $0.8989 \pm 0.0002$ & -- \\
Label Smoothing & $0.8988 \pm 0.0001$ & -0.01\% \\
Knowledge Distillation & $0.9006 \pm 0.0002$ & +0.19\% \\
\textbf{Multihead RoLGaL} & $\mathbf{0.9016 \pm 0.0001}$ & \textbf{+0.31\%} \\
\bottomrule
\end{tabular}
\label{tab:noise_baselines}
\vspace{-2mm}
\end{table}

\paragraph{\textbf{Comparison with LS and KD.}}
Table~\ref{tab:noise_baselines} shows that LS fails to improve over the noisy baseline, while KD achieves a +0.19\% AUC lift. In contrast, Multihead RoLGaL achieves a +0.31\% lift, a 63\% relative improvement over KD. This suggests that selective label correction is more robust than uniform smoothing or broad teacher supervision when the training stream contains corrupted labels.

KD remains highly competitive on relatively clean benchmark data, where the teacher provides a useful stabilizing signal. Under explicit label corruption, however, teacher supervision is less targeted because it does not directly identify which samples should be corrected. RoLGaL applies correction selectively: label diffusion produces a soft corrected target, and the guardrail flags high-risk samples whose recovered labels strongly deviate from temporal references.

\paragraph{\textbf{Noise-Level Sensitivity.}}
We further vary the label-flipping probability $\eta \in \{0.01, 0.05, 0.10\}$ and compare Singlehead and Multihead RoLGaL against the corresponding noisy baseline.

\begin{table}[h]
\centering
\small
\vspace{-2mm}
\caption{\textbf{Robustness under Injected Label Noise.}}
\vspace{-2mm}
\resizebox{\columnwidth}{!}{%
    \setlength{\tabcolsep}{4pt}
    \begin{tabular}{lccc}
    \toprule
    \textbf{Noise ($\eta$)} & \textbf{Baseline} & \textbf{Singlehead RoLGaL} & \textbf{Multihead RoLGaL} \\
     & & \textbf{($K=1$)} & \textbf{($K=2$)} \\
    \midrule
    {\bf $0.01$} & $0.8989 \pm 0.0002$ & $0.9013 \pm 0.0002$ \footnotesize{(+0.27\%)} & $\mathbf{0.9016 \pm 0.0001}$ \footnotesize{(\textbf{+0.31\%})} \\
    {\bf $0.05$} & $0.8900 \pm 0.0002$ & $0.8930 \pm 0.0002$ \footnotesize{(+0.34\%)} & $\mathbf{0.8931 \pm 0.0001}$ \footnotesize{(\textbf{+0.34\%})} \\
    {\bf $0.10$} & $0.8814 \pm 0.0003$ & $0.8850 \pm 0.0003$ \footnotesize{(+0.41\%)} & $\mathbf{0.8852 \pm 0.0004}$ \footnotesize{(\textbf{+0.43\%})} \\
    \bottomrule
    \end{tabular}%
}
\label{tab:noise_robustness}
\vspace{-2mm}
\end{table}

Table~\ref{tab:noise_robustness} shows that RoLGaL consistently outperforms the baseline across all tested noise levels. The relative AUC lift increases from +0.31\% at $\eta=0.01$ to +0.43\% at $\eta=0.10$, indicating that the framework remains effective as injected label noise becomes more severe.

\paragraph{\textbf{Parameter Tuning.}}
To reduce tuning bias, we use the same learning rate of $1e-3$ across all models and fix RoLGaL hyperparameters across experiments. Unless otherwise specified, we set $\lambda=1$ and use fixed diffusion variance and guardrail threshold configurations for each head.

\subsection{Component Ablation Study}

We conduct ablation studies to understand the contribution of each RoLGaL component under injected label noise. Table~\ref{tab:ablation_study} reports results at $\eta=0.01$, covering multi-head scaling and the contribution of the guardrail and label diffusion modules.

Increasing the number of heads from $K=1$ to $K=2$ improves the AUC lift from +0.27\% to +0.31\% and reduces variance. Using $K=3$ achieves similar performance, suggesting diminishing returns from additional heads in this setting. Removing the guardrail causes the largest performance drop, reducing the lift to +0.12\%, confirming that reference-guided correction is the most important component. Removing label diffusion also reduces performance, showing that soft-label correction complements guardrail-based filtering.

\begin{table}[h]
\centering
\small
\vspace{-2mm}
\caption{\textbf{Component Ablation ($\eta=0.01$).} We report AUC Mean $\pm$ Std and relative lift.}
\vspace{-2mm}
\begin{tabular}{lcc}
\toprule
\textbf{Configuration} & \textbf{AUC (Mean $\pm$ Std)} & \textbf{Lift ($\Delta\%$)} \\
\midrule
\multicolumn{3}{l}{\textit{A. Multi-Head Scaling (Full RoLGaL)}} \\ \hline
Baseline & $0.8989 \pm 0.0002$ & 0.00\% \\
RoLGaL ($K=1$) & $0.9013 \pm 0.0002$ & +0.27\% \\
\textbf{RoLGaL ($K=2$)} & $\mathbf{0.9016 \pm 0.00005}$ & \textbf{+0.31\%} \\
RoLGaL ($K=3$) & $0.9016 \pm 0.00008$ & +0.30\% \\
\midrule
\multicolumn{3}{l}{\textit{B. Module Contribution (Fixed $K=2$)}} \\ \hline
No Guardrail & $0.8999 \pm 0.0001$ & +0.12\% \\
No Label Diffusion & $0.9015 \pm 0.0001$ & +0.29\% \\
\textbf{Full RoLGaL} & $\mathbf{0.9016 \pm 0.00005}$ & \textbf{+0.31\%} \\
\bottomrule
\end{tabular}
\label{tab:ablation_study}
\vspace{-2mm}
\end{table}

\subsection{Online Production Validation}

To evaluate practical impact, we deployed RoLGaL in a large-scale ads delivery system and compared it against the production baseline in an online A/B test.

\paragraph{\textbf{Deployment Efficiency.}}
RoLGaL is implemented as an auxiliary training task. During serving, the auxiliary head is discarded and only the optimized main head is retained. Therefore, RoLGaL introduces zero inference latency overhead.

\paragraph{\textbf{Offline Production Validation.}}
Before launch, RoLGaL was evaluated on a hold-out production dataset and achieved a \textbf{-0.29\%} improvement in Normalized Entropy (NE) over the baseline. This provides a calibration-sensitive offline signal before online testing, while preserving the serving graph.

\paragraph{\textbf{Online A/B Test.}}
We conducted a 12-day online A/B test on global traffic. As shown in Table~\ref{tab:online_ab}, RoLGaL achieved a statistically significant \textbf{+0.23\%} lift on a primary revenue-related business metric ($p < 0.05$), while adding no inference latency.

\begin{table}[h]
\centering
\vspace{-2mm}
\caption{\textbf{A/B Test Results (12-day window).} RoLGaL achieves statistically significant gains over the baseline on a primary revenue-related business metric.}
\vspace{-2mm}
\begin{tabular}{lc}
\toprule
\textbf{Metric Segment} & \textbf{Relative Lift} \\
\midrule
Global Traffic & +0.23\% $\pm$ 0.18\% \\
\bottomrule
\end{tabular}
\label{tab:online_ab}
\vspace{-2mm}
\end{table}

\paragraph{\textbf{Broader Deployment.}}
The online A/B test was conducted on a flagship production ranker and served as the initial validation of RoLGaL under live traffic. After this positive result, the framework was adopted across 10+ production CVR models spanning different conversion objectives, including purchases, app installs, and other lower-funnel events. This broader rollout suggests that the auxiliary-task design is not tied to a single model or objective and can be integrated into mature ranking systems while preserving serving-time efficiency.

Overall, the public experiments and production results provide complementary evidence: RoLGaL improves robustness under controlled noisy-label stress tests, remains practical under strict serving constraints, and generalizes across multiple production conversion objectives.

\section{Conclusion and Future Work}
\label{sec:conclusion}

We introduced RoLGaL, a robust continual training framework for CVR prediction under heterogeneous label noise. By combining label diffusion, guardrail-guided correction, and auxiliary-task training, RoLGaL improves representation robustness while preserving the primary serving target and adding zero inference-time overhead.

Public benchmark experiments show that RoLGaL improves offline ranking quality and is more robust than Label Smoothing and Knowledge Distillation under injected label noise. Production validation further demonstrates practical impact: RoLGaL achieves a statistically significant +0.23\% lift in a primary revenue-related business metric in online A/B testing and has been adopted across 10+ production CVR models. Together, these results show that selective label correction can improve continual ads ranking systems under both controlled noisy-label settings and real production constraints.

\paragraph{Future Directions.}
RoLGaL can be extended to broader ads and recommendation settings. First, RoLGaL can be extended to CTR prediction models, where click labels are more abundant but still noisy due to accidental clicks, exploratory browsing, and position or presentation bias. Our additional Avazu experiment in Appendix~\ref{sec:appendix-avazu} provides preliminary evidence that RoLGaL remains robust in a public CTR prediction setting. Second, future work can adapt label diffusion and guardrail filtering to pairwise or listwise objectives~\cite{lyu2023pairwise, Lin2024RankingLossSparseFeedback}, where one corrupted label may affect multiple comparisons. Third, for sequential recommendation models such as SASRec~\cite{kang2018self}, RoLGaL could provide reliability-aware attention masks that downweight noisy historical interactions. Finally, future work will evaluate RoLGaL under more structured attribution-delay noise, delayed-feedback baselines, and richer offline calibration diagnostics.

\bibliographystyle{ACM-Reference-Format}
\bibliography{sample-base}

\appendix

\section{Additional Results on Avazu}
\label{sec:appendix-avazu}

To further evaluate whether RoLGaL generalizes beyond the Criteo Attribution dataset, we conduct an additional experiment on the Avazu CTR Prediction dataset~\cite{avazu2014ctr}. Although Avazu is a CTR dataset rather than a CVR benchmark, it provides a different public ads prediction setting with distinct feature and noise characteristics. We use a streaming-style setup with injected label noise ($\eta=0.10$) and compare RoLGaL against Knowledge Distillation (KD), the strongest baseline from the clean Criteo experiment.

\begin{table}[h]
\centering
\small
\vspace{-2mm}
\caption{\textbf{Additional Results on Avazu with Injected Noise ($\eta=0.10$).} RoLGaL maintains robustness on a different public ads dataset.}
\vspace{-2mm}
\setlength{\tabcolsep}{4pt}
\begin{tabular}{lcc}
\toprule
\textbf{Configuration} & \textbf{AUC} ($\uparrow$) & \textbf{Lift ($\Delta\%$)} \\
\midrule
Baseline & $0.7536 \pm 0.0004$ & -- \\
Knowledge Distillation & $0.7535 \pm 0.0010$ & -0.01\% \\
\textbf{Multihead RoLGaL ($K=2$)} & $\mathbf{0.7543 \pm 0.0007}$ & \textbf{+0.10\%} \\
\bottomrule
\end{tabular}
\label{tab:avazu_results}
\vspace{-2mm}
\end{table}

As shown in Table~\ref{tab:avazu_results}, RoLGaL maintains a positive AUC lift on Avazu under injected noise, while KD slightly underperforms the baseline. This result is directionally consistent with the Criteo noise experiments: teacher-based stabilization can be competitive when labels are relatively clean, but it is less effective when explicit label corruption is introduced. Although Avazu is not a CVR benchmark, the result provides supporting public evidence that RoLGaL-style robust training can extend to another ads prediction task. We therefore view Avazu as complementary validation, while leaving broader cross-task evaluation for future work.

\end{document}